\documentclass{article}
\usepackage{microtype}
\usepackage{graphicx}
\usepackage{pifont}
\usepackage{booktabs}
\usepackage{multirow}
\usepackage{flushend}
\usepackage{placeins}
\makeatletter
\let\inputrows\@@input
\makeatother
\usepackage{hyperref}
\providecommand{\doi}[1]{\href{https://doi.org/#1}{doi: \nolinkurl{#1}}}

\usepackage[preprint]{icml2027}
\usepackage{amsmath,amssymb}

\newcommand{\papertitle}{PivotDraft: Redrafting Beyond the First Tree in Speculative Decoding}
\icmltitlerunning{PivotDraft: Redrafting Beyond the First Tree}

\begin{document}
\raggedbottom
\twocolumn[
  \icmltitle{\papertitle}
  \begin{icmlauthorlist}
    \icmlauthor{Lingxiao Fu}{henu}
    \icmlauthor{Tianci Meng}{henu}
    \icmlauthor{Wenji Wang}{henu}
    \icmlauthor{Haoyu Li}{henu}
    \icmlauthor{Xiaotong Ji}{henu}
    \icmlauthor{Rui Zhai}{henu,center}
    \icmlauthor{Ke Lu}{henu,ucas}
  \end{icmlauthorlist}
  \icmlaffiliation{henu}{School of Software, Henan University, Kaifeng, Henan 475000, China.\space}
  \icmlaffiliation{center}{Henan Provincial Engineering Research Center of Intelligent Data Processing, Kaifeng, Henan 475000, China.\space}
  \icmlaffiliation{ucas}{School of Engineering Science, University of Chinese Academy of Sciences, Beijing 100049, China}
  \icmlcorrespondingauthor{Rui Zhai}{\href{mailto:zr@henu.edu.cn}{zr@henu.edu.cn}}
  \vskip 0.3in
]
\printAffiliationsAndNotice{}

\begin{abstract}
Under a fixed verification budget, tree-based speculative decoding trades branching width against path depth, limiting the target model to one bonus token once verification reaches a leaf. Previewing a draft tree with an intermediate proxy identifies a promising path, yet pruning existing branches cannot add tokens beyond its leaves, while redrafting within the round risks duplicate prefix-cache overhead and cascading rejections from proxy errors. To address these challenges, we introduce \textbf{PivotDraft}, which adds a shared-cache FP8 preview-and-redraft stage before single-pass BF16 verification. Reading the target's confirmed BF16 KV cache directly, the FP8 proxy traces a provisional trunk and predicts an in-tree or off-tree endpoint, from which the parallel block drafter expands a continuation subtree. Across five datasets (HumanEval, MBPP, GSM8K, MATH-500, and Stanford Alpaca) on Qwen3-4B and Qwen3-8B under greedy decoding and temperature-one sampling, PivotDraft raises mean acceptance length to 16.75--19.57 tokens with exact token-level equivalence to the same-width BF16 reference, achieving 7.54--13.07$\times$ end-to-end speedup over BF16 autoregressive decoding and outperforming the fastest tuned direct trees by 9.28\%--13.87\%.
\end{abstract}

\begin{figure}[!t]
\centering
\includegraphics[width=\columnwidth]{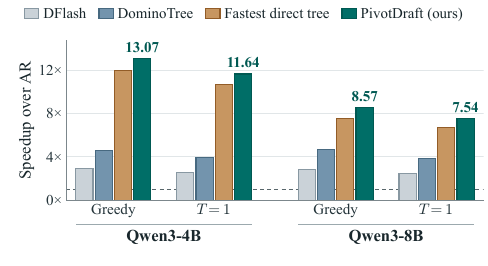}
\caption{End-to-end speedup over single-token BF16 autoregressive decoding (AR, dashed line) on prompts pooled from five datasets. PivotDraft achieves $7.54$--$13.07\times$ the throughput of AR and exceeds the fastest Domino direct tree by $9.28$--$13.87\%$.}
\label{fig:intro-speedup}
\end{figure}

\section{Introduction}

When a code assistant completes a function or a dialogue model streams a reply, the time between successive tokens determines how long the user waits for the remaining text. An autoregressive language model ordinarily needs one target-model pass for each subsequent token. Speculative decoding can shorten that wait by having a cheaper model draft several tokens ahead. The target checks the proposed positions in parallel and can advance several tokens in one pass while preserving its sampling distribution \citep{leviathan}. Distribution-preserving verification rules have also been developed for whole blocks and for multiple competing drafts \citep{blockverify,multidraft}.

How much time parallel verification saves depends in part on how many proposed tokens the target accepts and how long they take to draft. The drafter can generate a single candidate sequence one token at a time \citep{leviathan,distillspec}. A longer chain gives the target an opportunity to accept more tokens, but each additional guess costs another sequential draft step. If the target rejects an early token, every later guess in the chain was conditioned on a prefix that will never be emitted. The drafter has already paid to generate that suffix \citep{draftverify}. Adaptive-length methods limit this cost by checking early guesses while drafting continues or by stopping when the drafter becomes uncertain \citep{pearl,draftstop}. Even with adaptive stopping, a single chain offers the target only one candidate at each position.

To give the target alternatives at an uncertain position, the drafter can place several possible next tokens on sibling branches of a tree. Parallel drafters use target hidden features or interacting prediction heads to propose several future positions in one pass \citep{dflash,amphista,dflare}. A lightweight recurrent head can condition later predictions on earlier choices within the block \citep{domino}. These scores can guide tree expansion \citep{dominotree}. Other tree policies allocate candidate nodes by expected acceptance or prune branches using constraints on token sequences \citep{opttree,dartparallel}. A target that passes over the drafter's first choice can still follow a sibling and verify its descendants. Yet the drafter must allocate every verification row before it knows which branch the target will take. A row spent on a sibling is one fewer row available to extend a path. At a leaf the target can emit one successor, but generation beyond it requires another round.

Given this trade-off between branching and depth, an intermediate model can help predict which path is worth extending before the target runs. Cascades can use successively stronger models to check draft proposals \citep{staged,casspec}, or assign a more capable drafter to early positions and a cheaper one to later positions \citep{hcspec}. In quantized inference, an intermediate model can select a sequence from a draft tree for the target to verify \citep{zhangquant}. Selecting a path identifies a promising prefix, but filtering an existing tree cannot add a successor beyond its leaf. Giving that prefix back to the drafter could put new candidates within reach of the next target pass. The cost of a preview depends in part on how it reads the confirmed prefix. Long-context drafters can reduce this cost with a sparse or fixed-size draft cache \citep{magicdec,longspec}. The question, then, is whether extending the selected path lets the target accept enough additional tokens to justify the cost of previewing and drafting again.

To address this problem, we introduce PivotDraft, a speculative decoding framework that uses an FP8 preview to choose where to draft again before the target verifies the extended tree in a single pass. PivotDraft improves throughput over the fastest direct tree under both greedy decoding and temperature-one sampling (Figure~\ref{fig:intro-speedup}). Our contributions are threefold.
\begin{itemize}
    \item We propose a speculative decoding framework that extends a candidate tree within a decoding round. A single target pass verifies the previewed path, its newly drafted continuations, and retained alternatives within a fixed verification budget.
    \item Our FP8 proxy reads the BF16 target's cached keys and values for the confirmed prefix, avoiding a separate prefix cache. The block drafter uses hidden features from the previewed path to grow a new tree from the predicted endpoint, even when that token is absent from the initial tree.
    \item We test whether the extra draft pays for itself by comparing end-to-end throughput with tuned direct trees that use the same verifier. We vary cache sharing and endpoint redrafting independently and check generated sequences token by token against a BF16 autoregressive reference at the same verification width.
\end{itemize}

\section{Related work}

\paragraph{Speculative decoding and draft trees.}
In speculative decoding, a drafter proposes a sequence of tokens that the target model can verify in a single forward pass \citep{leviathan}. Tree-based methods extend this idea by letting the target verify several candidate continuations together \citep{specinfer}. Under a fixed verification budget, EAGLE-2 uses the drafter's confidence to decide which branches to expand \citep{eagle2}. Block drafters can score several future positions in parallel \citep{dflash}, and Domino conditions later predictions on earlier token choices within the block \citep{domino}. DominoTree uses these conditional scores to construct a candidate tree \citep{dominotree}. PivotDraft starts from such a tree and uses a preview to decide where the drafter should extend it before target verification.

\paragraph{Intermediate models and endpoint redrafting.}
Hierarchical decoders can use a larger drafter to check a smaller model's proposals or assign different positions to different drafters \citep{staged,cascadedrafting}. In HierSpec, an intermediate model checks draft trees over successive iterations to build a single sequence for the quantized target to verify \citep{zhangquant}. In PivotDraft, the FP8 preview predicts an endpoint and returns it to the block drafter together with hidden features from the previewed path. The drafter can extend even an endpoint whose token was absent from the initial tree. A single BF16 target pass then verifies the new continuations together with the previewed path and selected alternatives.

\begin{figure*}[!t]
\centering
\includegraphics[width=0.97\textwidth,height=0.724\textheight,keepaspectratio]{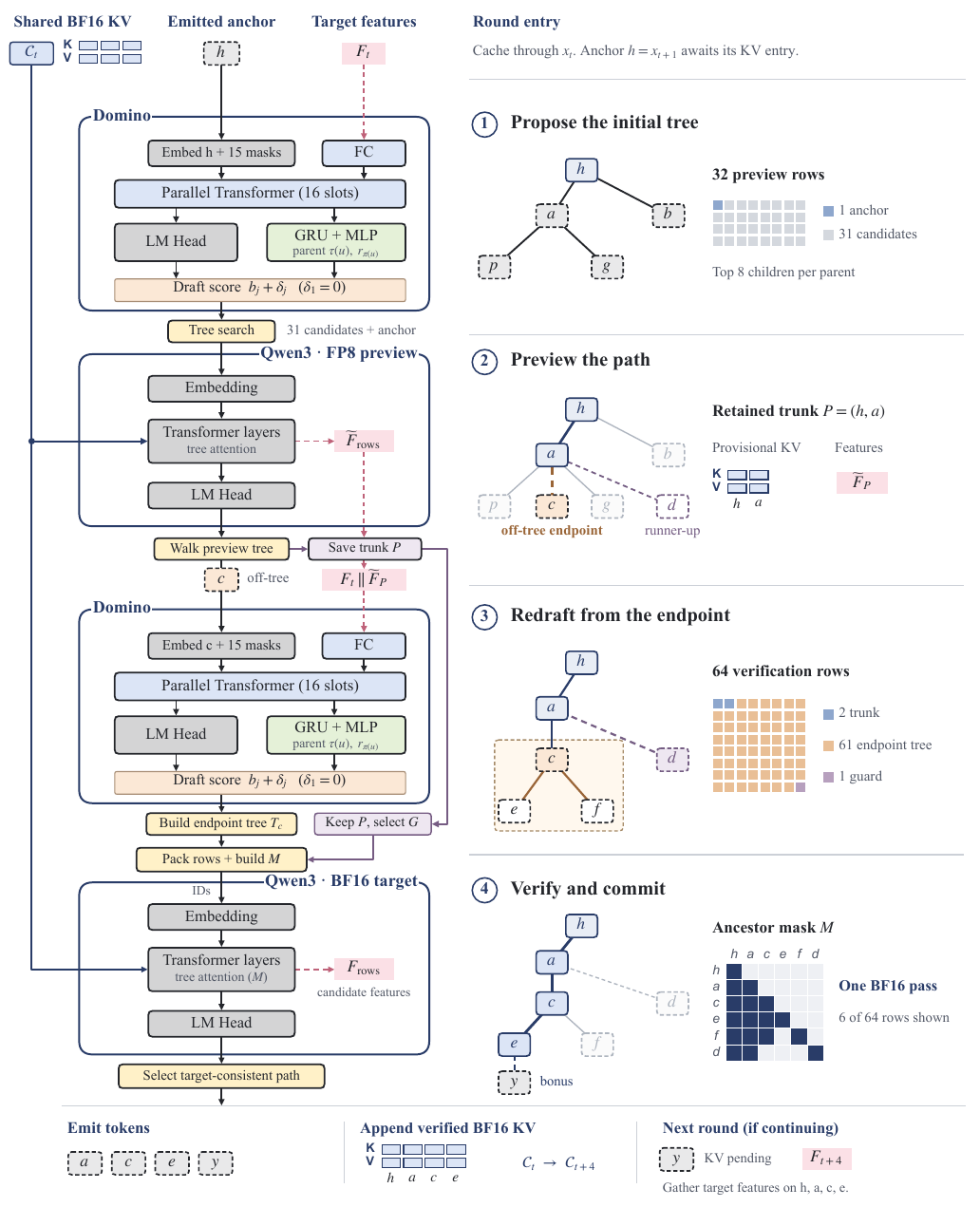}
\caption{One round of PivotDraft. The FP8 proxy uses the target's KV cache to preview Domino's draft tree and predicts the off-tree endpoint $c$. Domino redrafts from $c$, and a single BF16 verification pass emits $a,c,e$ and the bonus token $y$.}
\label{fig:architecture}
\end{figure*}

\paragraph{Reusing the confirmed prefix.}
An extra model pass incurs a prefix cost if it maintains its own history. Prior work reduces cache traffic through hierarchical KV quantization \citep{quantspec}, uses verification attention to select entries for sparse drafting \citep{vegas}, or performs partial verification between full checks \citep{specpv}. H-Spec lets a parallel drafter attend to target KV while also conditioning on the target's last-token hidden state \citep{hspec}. QSpec shares quantized weights and cached keys and values across its two stages. It generates a draft sequence with W4A4 and verifies that sequence with W4A16 \citep{qspec}. In PivotDraft, an FP8 proxy reads the target's prefix cache to preview a tree already proposed by the block drafter. The same drafter then uses the predicted endpoint and the hidden features along the previewed path to propose new continuations. A single BF16 target pass verifies these continuations together with the previewed path and selected alternatives.

\section{Endpoint Redrafting in PivotDraft}
\label{sec:method}

With a fixed verification budget, each row spent on a sibling is one fewer row available to extend a path. When verification reaches a leaf, the target can emit one bonus token, but any continuation beyond it must wait for the next round. PivotDraft uses an FP8 preview to choose where to spend the remaining rows on a second draft. In Figure~\ref{fig:architecture}, the FP8 proxy follows $h$ to $a$ and predicts $c$, a token outside the initial tree. Redrafting from $c$ adds $e$ and $f$ to the candidates that the BF16 target can verify in the same pass.

\subsection{Previewing a draft tree with shared target KV}

Choosing a branch to extend requires an estimate of the path the target will take. We first build a candidate tree rooted at the last emitted token $h=x_{t+1}$. The BF16 target has cached the confirmed prefix through $x_t$, so $h$ has no cached KV entry yet. Given $h$ and the target's hidden features, the Domino backbone scores 16 draft positions in parallel \citep{domino}. A recurrent head conditions each candidate's score on its path \citep{dominotree}. We rank paths by cumulative log-probability and retain the root and 31 candidates in the single-request setting. Under sampling, the preview approximates predecessor states to avoid a separate recurrent update for every candidate history (Appendix~\ref{app:method-details}).

A proxy with a private KV cache must process the prompt and update its own cache as tokens are confirmed. The BF16 target already holds keys and values for that prefix. To avoid duplicating this work, the FP8 proxy reads those entries directly and computes provisional KV only for the uncached suffix. At node $u$, the visible positions and the source of their keys and values are
\begin{equation}
\begin{aligned}
 \mathcal I_u &= \mathcal H_t \cup \mathcal P_s \cup \mathcal A(u),\\
 (k_i,v_i)&=\begin{cases}
    (k_i^{\rm target},v_i^{\rm target}), & i\in\mathcal H_t,\\
    (k_i^{\rm proxy},v_i^{\rm proxy}), & i\in\mathcal P_s\cup\mathcal A(u)
 \end{cases},
\end{aligned}
\label{eq:main-kv-source}
\end{equation}
where $\mathcal H_t$ is the confirmed prefix, $\mathcal P_s$ contains the $s$ trunk rows retained from an earlier preview in the round, and $\mathcal A(u)$ is the path from the current root through $u$. This gives the proxy branch-specific context without replaying the confirmed prefix.

To locate the next drafting anchor, the proxy follows its top prediction from the root while a matching child exists and the preview budget permits. Let $u_0,\ldots,u_{n-1}$ be the rows retained from this walk, subject to the preview budget. If $P$ is the trunk before the walk and $\tilde y_1(u)$ is the proxy's next-token choice at $u$, the update is
\begin{equation}
 P'=P\mathbin\Vert(u_0,\ldots,u_{n-1}),\qquad a'=\tilde y_1(u_{n-1}).
 \label{eq:main-endpoint}
\end{equation}
The endpoint $a'$ is a token prediction. It can seed a new draft even when it has no matching child in the initial tree. A round can include a second preview, starting from a tree drafted at that endpoint.

\subsection{Redrafting from the preview endpoint}

The endpoint identifies where to start the second draft, but the BF16 target has yet to compute hidden features along the trunk leading to it. Waiting for those features would require a target pass before the new candidates could be proposed. We instead give the same drafter the final endpoint $a'$ and the proxy features collected along the retained trunk $P'$. The drafter tracks a separate recurrent state for each continuation from $a'$ under both greedy decoding and sampling.

An early disagreement between proxy and target can make every descendant of the endpoint unreachable. To preserve a candidate on a plausible alternative branch, we keep the runner-up as a guard leaf at up to four trunk positions, choosing the smallest top-two score gaps below the margin threshold.

Let $G$ be these guards, $W$ the verification width, $F_t$ the confirmed target features, and $\widetilde F_{P'}$ the proxy features along the trunk. With $\Vert$ denoting concatenation, the endpoint tree is built as
\begin{equation}
\begin{aligned}
 B_{\rm tail}&=W-|P'|-|G|,\\
 \mathcal T_{\rm end}&=\operatorname{DraftTree}
       (a',\,F_t\mathbin\Vert\widetilde F_{P'};\,B_{\rm tail}),
\end{aligned}
\label{eq:main-redraft}
\end{equation}
where $\operatorname{DraftTree}$ denotes the existing conditional tree builder, rooted at $a'$ with a budget of $B_{\rm tail}$ rows including its root. Figure~\ref{fig:architecture} shows the allocation for $W=64$, where two trunk rows and one guard leave 61 rows for the endpoint tree. This gives the drafter room to extend the previewed path while retaining an alternative at a low-margin decision.

\begin{algorithm}[!b]
\caption{One PivotDraft round with shared KV}
\label{alg:redraft}
\small
\begin{algorithmic}[1]
\REQUIRE Target prefix KV $\mathcal C_t$, anchor $h$, target features $F$, remaining output budget $b$.
\STATE Set $P\gets()$, $a\gets h$.
\FOR{at most two passes, while $b-|P|>7$}
  \STATE Draft 31 candidate nodes from $(a,F)$.
  \STATE Preview the tree with shared KV (Eq.~\ref{eq:main-kv-source}).
  \STATE Update $P,a$ (Eq.~\ref{eq:main-endpoint}). Append trunk features to $F$ and retain runner-ups and score gaps.
\ENDFOR
\STATE Select guards. Draft from $a$ with the remaining rows (Eq.~\ref{eq:main-redraft}) if the output budget permits.
\STATE Pack the trunk, endpoint tree and guards. Verify once with the BF16 target on $\mathcal C_t$.
\STATE Emit the target-consistent output (Eq.~\ref{eq:main-output}) through EOS or the cap. For a continuing request, commit the path KV and carry the successor forward.
\end{algorithmic}
\end{algorithm}

\subsection{Single-pass target verification}

Algorithm~\ref{alg:redraft} summarizes one decoding round. The trunk, guards and endpoint tree contain mutually exclusive continuations. If a packed row could attend to a sibling branch, the target would score its next token under a different prefix from the one used in serial decoding. We therefore verify all rows in one BF16 pass with a tree mask that exposes only the confirmed prefix and each row's own path. Let $\tau(u)$ be the token at node $u$ and $y(u)$ the target's next-token choice there. This is the greedy choice at $T=0$. At $T=1$, the target uses the same Gumbel draw as the serial reference at that output position. Starting at the root $v_0$, the verifier follows children whose tokens agree with the target. For the deepest such path $(v_0,\ldots,v_d)$, the matching rule and output are
\begin{equation}
\begin{aligned}
 \tau(v_i)&=y(v_{i-1}),\qquad 1\leq i\leq d,\\
 O&=(\tau(v_1),\ldots,\tau(v_d),y(v_d)).
\end{aligned}
\label{eq:main-output}
\end{equation}
The root token was already emitted. The target commits its BF16 KV entries for $v_0,\ldots,v_d$ and emits the path continuation plus the successor $y(v_d)$, stopping at EOS or the length cap. If generation continues, the successor becomes the next anchor. With the same noise and tie-breaking rule, the tree and serial outputs agree provided their numerical backends select the same token on each shared prefix. Appendix~\ref{app:method-details} gives the proof. Section~\ref{sec:agreement} checks finite-precision agreement empirically.

\section{Experiments}
\label{sec:experiments}

\begin{table*}[t]
\centering\small
\caption{End-to-end throughput $v$ (tokens/s) and mean acceptance length $k$ (output tokens per target verification) on 480 prompts at batch size one on a single \mbox{RTX 4080 SUPER}. The DSpark and H-Spec controls use our BF16 verifier. Each Domino tree is labeled by candidate node count and weight version. PivotDraft uses an FP8 preview that reads the BF16 target's prefix KV cache. AR emits one token per decode step. Underlining marks the fastest baseline by throughput.}
\label{tab:main}
\setlength{\tabcolsep}{3pt}
\begin{tabular*}{\textwidth}{@{\extracolsep{\fill}}lrrrrrrrr@{}}
\inputrows tables/method_columns.tex
\inputrows tables/all_methods.tex
\midrule
\inputrows tables/primary.tex
\bottomrule
\end{tabular*}
\end{table*}

\paragraph{Hardware.}
We ran each experiment on a single GPU. On our cloud instances, \texttt{nvidia-smi} reported the model as NVIDIA GeForce RTX 4080 SUPER and total device memory as 32,760~MiB (approximately 32~GiB).

\paragraph{Workload and timing.}
We evaluate Qwen3-4B and Qwen3-8B \citep{qwen} on a fixed set of 480 prompts, with 160 each for code, mathematics, and instruction following. The code prompts comprise 48 from HumanEval \citep{humaneval} and 112 from MBPP \citep{mbpp}. The math prompts comprise 80 each from GSM8K \citep{gsm} and MATH-500 \citep{math500}. Instruction prompts come from Stanford Alpaca \citep{alpaca}. Every method receives the same prompt IDs at each temperature. Generation stops at EOS or 1,024 new tokens. We time one request at a time and run each method once per prompt and temperature. The timer includes prefill, drafting, preview, target verification, cache updates, and retrieval of output tokens. Loading, graph capture, and warmup precede timing.

\paragraph{Controls.}
Table~\ref{tab:main} compares each method on the same prompts and hardware. We run published implementations or evaluators for DominoTree, DARTree, TreeSpark, DFlash, and EAGLE-3 \citep{dominotree,dartree,treespark,dflash,eagle}. For a comparison within PivotDraft's execution stack, we also run DSpark and H-Spec trees, an H-Spec chain, and five direct Domino trees with the same BF16 verification implementation. For the Domino direct trees, each row label gives the number of candidate nodes and the draft checkpoint. \emph{Released} uses the published weights, \emph{adapted} uses a checkpoint distilled from target-model predictions, and \emph{rollout-tuned} uses a checkpoint tuned on target-generated sampling trajectories. The 127-node tree can spend twice as many verifier rows as PivotDraft. The standard autoregressive (AR) baseline uses BF16 Transformers/SDPA with a dynamic KV cache and processes one new token per decode step after prefill.

\subsection{Comparison with speculative decoders}

DominoTree is the fastest of the five published implementations or evaluators in all four settings (Table~\ref{tab:main}). On Qwen3-8B with greedy decoding, PivotDraft reaches 266.26 tokens/s, compared with 144.87 for DominoTree, 141.20 for DARTree and 87.53 for DFlash. Across both models and decoding modes, PivotDraft delivers $1.84$--$2.97\times$ the throughput of this DominoTree implementation.

The gap narrows when the competing trees use our verifier. On 8B with greedy decoding, the DSpark conditional tree reaches 212.41 tokens/s and the rollout-tuned 127-node Domino tree reaches 233.84. Against the latter, PivotDraft gains 13.87\%. At temperature one, the gain over the same 127-node tree is 11.92\%. On 4B, the 63-node rollout-tuned tree is fastest at both temperatures, and PivotDraft improves on it by 9.40\% for greedy decoding and 9.28\% for sampling. The advantage also holds within each task domain (Table~\ref{tab:domains}). Appendix~\ref{app:dataset-results} breaks down Table~\ref{tab:main} by dataset. Relative to standard BF16 AR, PivotDraft achieves $13.07\times$ the throughput with greedy decoding and $11.64\times$ at temperature one on Qwen3-4B. The corresponding ratios on Qwen3-8B are $8.57\times$ and $7.54\times$.

\begin{figure}[H]
\centering
\includegraphics[width=\columnwidth]{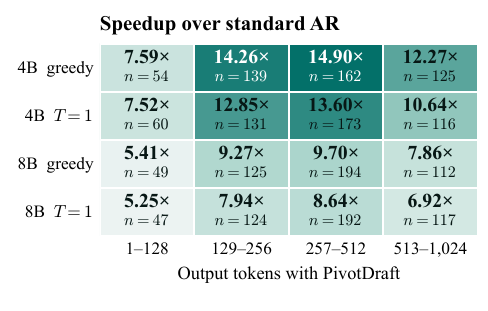}
\caption{PivotDraft speedup over single-token BF16 autoregressive decoding on 480 prompts grouped by PivotDraft output length ($n$ prompts per cell).}
\label{fig:output-length}
\end{figure}

Grouping the 480 prompts by PivotDraft output length shows a speedup over single-token BF16 AR in every bin for both target sizes and decoding modes (Figure~\ref{fig:output-length}). The largest speedups occur in the 257--512-token bin in all four settings, ranging from $8.64\times$ on Qwen3-8B at $T=1$ to $14.90\times$ on Qwen3-4B under greedy decoding.

\begin{table*}[t]
\centering\footnotesize
\caption{Aggregate output throughput (tokens/s) by number of concurrent requests in SGLang. Bold marks the highest throughput for each target, dataset and load.}
\label{tab:serving}
\setlength{\tabcolsep}{2.5pt}
\begin{tabular*}{\textwidth}{@{\extracolsep{\fill}}clrrrrrrrrrr@{}}
\toprule
\multirow{2}{*}[-2pt]{Target} & \multicolumn{1}{c}{\multirow{2}{*}[-2pt]{Method}} & \multicolumn{5}{c}{Stanford Alpaca} & \multicolumn{5}{c}{MBPP}\\
\cmidrule(lr){3-7}\cmidrule(l){8-12}
 & & 2 & 4 & 8 & 16 & 32 & 2 & 4 & 8 & 16 & 32\\
\midrule
\inputrows tables/serving.tex
\bottomrule
\end{tabular*}
\end{table*}

\begin{figure*}[!t]
\centering
\includegraphics[width=\textwidth]{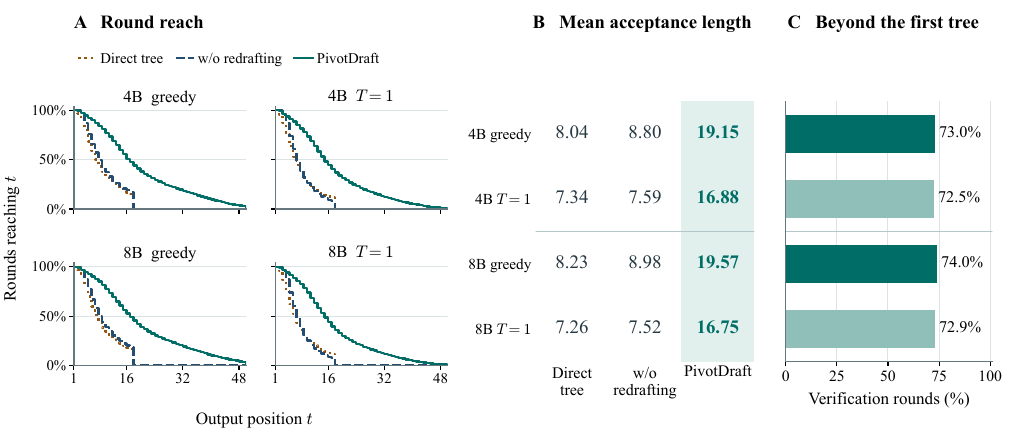}
\caption{\textbf{A.} Fraction of verification rounds emitting at least $t$ tokens, including any bonus token. \textbf{B.} Mean tokens emitted per verification for the 63-node rollout-tuned direct tree and for PivotDraft with and without endpoint redrafting (64 verification rows each). \textbf{C.} Fraction of PivotDraft rounds accepting an endpoint-drafted path absent from the initial tree (bonus tokens excluded).}
\label{fig:round-reach}
\end{figure*}

\subsection{Throughput under concurrent requests}

We next measure aggregate output throughput in SGLang on the same single-GPU configuration with 2, 4, 8, 16, and 32 concurrent requests. For each target model, all methods use greedy decoding on the same 128 prompts per dataset (Stanford Alpaca and MBPP), with a limit of 2,048 new tokens per request. For both target models, our SGLang implementation reuses BF16 activations and KV entries from the preview to verify the extended draft tree (Section~\ref{sec:preview-weights}).

PivotDraft achieves the highest throughput in all 20 comparisons (Table~\ref{tab:serving}). Its lead over Domino, the fastest baseline throughout, ranges from 16.4\% to 35.0\% on Alpaca and from 2.4\% to 18.4\% on MBPP. With 32 concurrent requests on Qwen3-8B, PivotDraft serves 1,146.9 tokens/s on Alpaca and 1,728.3 tokens/s on MBPP, exceeding Domino by 31.8\% and 16.5\%, respectively.

\subsection{FP8 preview weight storage}
\label{sec:preview-weights}

Sharing the target's KV cache avoids storing a second copy of the confirmed prefix, but the preview still requires its own projection weights. For both target models, our single-request implementation keeps the BF16 target weights for verification and stores FP8 copies of the attention and MLP projections in all 36 layers, together with an FP8 output head.

To avoid recomputing the first 35 layers for nodes already in the initial draft tree, the default SGLang serving path evaluates those layers in BF16 and retains their activations and KV entries for verification. The final layer uses FP8 projections to produce the preview hidden states, and the FP8 output head selects two tokens per node from the full vocabulary for rescoring with the BF16 output weights. Restricting the additional FP8 weights to the final layer's projections and the output head reduces preview weight storage from 3.75 to 0.46~GiB on Qwen3-4B and from 7.05 to 0.76~GiB on Qwen3-8B relative to the single-request implementation (Table~\ref{tab:preview-weights}). In our SGLang implementation, the additional FP8 preview weights amount to 5.3\% of the combined BF16 target and Domino drafter weight size for Qwen3-4B and 4.4\% for Qwen3-8B.

\begin{table}[H]
\centering\footnotesize
\caption{Additional FP8 preview weight storage (GiB) on Qwen3-4B and Qwen3-8B, calculated from the shapes of the FP8 weight tensors allocated at initialization, using one byte per element.}
\label{tab:preview-weights}
\setlength{\tabcolsep}{2pt}
\begin{tabular*}{\columnwidth}{@{\extracolsep{\fill}}lrrrr@{}}
\toprule
\multirow{2}{*}[-2pt]{FP8 weights} & \multicolumn{2}{c}{Qwen3-4B} & \multicolumn{2}{c}{Qwen3-8B}\\
\cmidrule(lr){2-3}\cmidrule(l){4-5}
 & Single request & SGLang & Single request & SGLang\\
\midrule
Attention/MLP & 3.384 & 0.094 & 6.469 & 0.180\\
Output head & 0.362 & 0.362 & 0.580 & 0.580\\
\midrule
\textbf{Total} & \textbf{3.75} & \textbf{0.46} & \textbf{7.05} & \textbf{0.76}\\
\bottomrule
\end{tabular*}
\end{table}

After allocating its KV cache pools and capturing CUDA graphs at startup, the PivotDraft server running in SGLang reported 9.12--9.13~GiB of free GPU memory for Qwen3-4B and 3.92--3.93~GiB for Qwen3-8B.

\subsection{Ablation of KV sharing and endpoint redrafting}

We ablate KV sharing and endpoint redrafting on the 480 prompts from the single-request comparison (Table~\ref{tab:ablation-throughput}). Disabling redrafting restricts verification to the initial tree. Disabling KV sharing gives the FP8 proxy a private cache for the confirmed prefix. We also disable both components together. For each ablation, we relate end-to-end throughput $v$ to the mean post-prefill tokens emitted per verification $k$ and the full request time amortized over verification passes $m$,
\begin{equation}
 v=\frac{k+N/R}{m},
 \label{eq:main-throughput}
\end{equation}
where $N$ is the number of requests and $R$ the total number of verification passes. The $N/R$ term accounts for the first token emitted at prefill for each request. Appendix~\ref{app:cost} gives the counting conventions.

\begin{table}[!htb]
\centering\footnotesize
\caption{Ablation of endpoint redrafting and KV sharing on 480 prompts with FP8 preview. We report throughput $v$ (tokens/s), mean acceptance length $k$ (tokens per target verification) and throughput change $\Delta$ relative to PivotDraft.}
\label{tab:ablation-throughput}
\setlength{\tabcolsep}{2pt}
\begin{tabular*}{\columnwidth}{@{\extracolsep{\fill}}lrrrrrr@{}}
\toprule
\multicolumn{1}{@{}c}{\multirow{2}{*}[-2pt]{Configuration}}
  & \multicolumn{3}{c}{Greedy} & \multicolumn{3}{c@{}}{$T=1$}\\
\cmidrule(lr){2-4}\cmidrule(l){5-7}
  & \multicolumn{1}{c}{$v$} & \multicolumn{1}{c}{$k$} & \multicolumn{1}{c}{$\Delta$ (\%)}
  & \multicolumn{1}{c}{$v$} & \multicolumn{1}{c}{$k$} & \multicolumn{1}{c@{}}{$\Delta$ (\%)}\\
\midrule
\inputrows tables/ablation_throughput.tex
\bottomrule
\end{tabular*}
\end{table}

On Qwen3-8B with greedy decoding and shared KV, endpoint redrafting increased mean post-prefill tokens per verification from 8.98 to 19.57. Amortized time per verification rose from 48.23 to 73.70\,ms, but the target needed only 9,589 passes, down from 20,911, to emit the same 187,689 post-prefill tokens. End-to-end throughput rose from 186.56 to 266.26 tokens/s. Across both target sizes and decoding modes, redrafting reduced the number of passes in 1,918 of 1,920 paired runs. The other two pairs used the same number, and all pairs produced identical token sequences.

Holding endpoint redrafting fixed shows a different effect. With KV sharing disabled, PivotDraft emits 18.32 post-prefill tokens per verification on the same 8B condition. Its amortized full-request time per verification is 85.07\,ms, including the work to maintain and query the private cache. Reading the target cache removes the separate prefix update and changes the states available to the proxy. The combined effect is a 23.30\% throughput gain over private-cache redrafting.

On Qwen3-4B and Qwen3-8B, respectively, 50.9\% and 52.8\% of greedy rounds reached at least 16 output tokens with endpoint redrafting, compared with 19.0\% and 20.5\% without it. At temperature one, endpoint redrafting reached this distance in 44.4\% and 43.9\% of rounds, compared with 9.4\% and 8.9\% without it (Figure~\ref{fig:round-reach}A). Across the four settings, PivotDraft averaged 16.75--19.57 tokens per verification, compared with 7.52--8.98 without endpoint redrafting and 7.26--8.23 for the same-width direct tree (Figure~\ref{fig:round-reach}B). In 72.5--74.0\% of PivotDraft rounds, the target committed at least one endpoint-drafted candidate on a path absent from the first tree (Figure~\ref{fig:round-reach}C).

\subsection{Output Agreement}
\label{sec:agreement}

Across 480 prompts and two target models, all 1,920 PivotDraft outputs from greedy decoding and temperature-one sampling matched the 64-row BF16 serial reference token for token. Appendix~\ref{app:runtime} reports a separate comparison with Hugging Face's single-token BF16 implementation on Qwen3-8B.

\FloatBarrier
\section{Conclusion}
PivotDraft extends a draft tree within a decoding round. An FP8 proxy reads the target's BF16 prefix KV cache to predict an endpoint. The block drafter extends that endpoint before the target verifies the previewed path and new continuations in one pass. At a fixed width of 64 rows, endpoint redrafting more than doubled the mean tokens emitted per verification in all four single-request settings. In 72.5--74.0\% of rounds, the target followed an endpoint-drafted path absent from the initial tree.

Across five datasets, PivotDraft exceeded the fastest tuned direct tree by 9.28\%--13.87\% in single-request throughput on Qwen3-4B and Qwen3-8B under greedy decoding and temperature-one sampling. All 1,920 outputs matched the same-width BF16 serial reference token for token. In SGLang, PivotDraft led all tested baselines on Alpaca and MBPP at every tested load from 2 to 32 concurrent requests.

\section{Limitations}
We focused our evaluation on Qwen3-4B and Qwen3-8B because adapting and fine-tuning drafters for additional targets was beyond our compute budget. We hope this work encourages others to explore whether a shared-KV preview can guide a second draft as effectively on larger models and across model families.

\section*{Impact Statement}
The system changes the computation used to generate an answer. On the tested workload it reduces the time needed to generate tokens for one request. Effects on deployment cost, energy consumption and resource availability depend on workload and hardware.

\section*{AI Use Disclosure}
We used GPT 6.2 to polish the English in this manuscript.

\setlength{\bibsep}{3.5pt}
\bibliographystyle{icml2027}
\bibliography{references}
\flushcolsend
\clearpage\onecolumn\appendix
\numberwithin{equation}{section}

\section{Benchmark and implementation details}
\label{app:benchmark}
The single-request comparison in Table~\ref{tab:main} used 480 prompts from five datasets. Prompt lengths ranged from 17 to 407 tokens under the Qwen3 chat template with thinking disabled. None of the 480 tokenized prompts exactly matched any of the 2,933 distinct prompt sequences recorded in our earlier experiments. Generation stopped at EOS or after 1,024 new tokens. Table~\ref{tab:domains} reports the mean output length and the number of requests that reached the cap in each domain.

The benchmark covers 15 configurations for greedy decoding and 16 for temperature-one sampling per target. The additional sampling control is a Domino chain with rejection sampling (Table~\ref{tab:main}).

We computed 95\% confidence intervals for PivotDraft's throughput gains using 10,000 paired bootstrap samples, resampling prompts within each dataset and reselecting the fastest Domino direct tree in each sample.

\begin{center}
\small
\begin{tabular}{llrc}
\toprule
Target & Decoding & Throughput gain (\%) & 95\% CI (\%)\\
\midrule
Qwen3-4B & Greedy & 9.40 & [8.66, 10.10] \\
Qwen3-4B & $T=1$ & 9.28 & [8.48, 10.06] \\
Qwen3-8B & Greedy & 13.87 & [12.71, 15.01] \\
Qwen3-8B & $T=1$ & 11.92 & [10.36, 13.45] \\
\bottomrule
\end{tabular}
\end{center}

\begin{table}[H]
\centering\small
\caption{Per-domain comparison. Each row contains 160 prompts. The two speeds are those of PivotDraft and the fastest measured control for that domain. Length is the mean PivotDraft output in tokens, and Capped counts requests reaching 1,024 tokens.}
\label{tab:domains}
\setlength{\tabcolsep}{3.5pt}
\begin{tabular}{lclrrrrr}
\toprule
Target & $T$ & Domain & PivotDraft & Control & Gain (\%) & Length & Capped\\
\midrule
\inputrows tables/domains.tex
\bottomrule
\end{tabular}
\end{table}

\subsection{Results by dataset}
\label{app:dataset-results}
Tables~\ref{tab:dataset-humaneval}--\ref{tab:dataset-alpaca} report the throughput and mean acceptance length from Table~\ref{tab:main}, pooled within each dataset. Underlining marks the fastest baseline for each model and decoding mode. The rejection-sampling chain was evaluated only at $T=1$. PivotDraft leads in all 20 settings, with gains over the fastest baseline ranging from 1.6\% on GSM8K (4B, $T=1$) to 16.0\% on HumanEval (8B, greedy).

\newcommand{\datasettable}[3]{%
  \begin{table}[H]
  \centering\footnotesize
  \caption{Throughput $v$ (tokens/s) and mean acceptance length $k$ on #2 (#3 prompts).}
  \label{tab:dataset-#1}
  \setlength{\tabcolsep}{3pt}
  \begin{tabular*}{\textwidth}{@{\extracolsep{\fill}}lrrrrrrrr@{}}
  \inputrows tables/method_columns.tex
  \inputrows tables/dataset_#1.tex
  \bottomrule
  \end{tabular*}
  \end{table}%
}
\datasettable{humaneval}{HumanEval}{48}
\datasettable{mbpp}{MBPP}{112}
\datasettable{gsm8k}{GSM8K}{80}
\datasettable{math500}{MATH-500}{80}
\datasettable{alpaca}{Stanford Alpaca}{160}

\section{Per-verification measurements}
\label{app:cost}
Endpoint redrafting can increase the number of tokens accepted per BF16 verification pass, yet previewing and redrafting also add latency to each decoding round. To formalize when this multi-stage round yields a net end-to-end speedup over a single direct tree, we decompose pooled throughput into mean acceptance length and amortized round latency,
\begin{equation}
 k=\frac{L-N}{R},\qquad m=\frac{S}{R},\qquad
 \frac{L}{S}=\frac{k+N/R}{m},
 \label{eq:cost}
\end{equation}
where $k$ is the mean post-prefill acceptance length per verification, $m$ is the amortized full-request wall time per verification, and $L/S$ is the pooled end-to-end throughput. Across $N$ evaluated requests, $L$ counts all emitted tokens, including bonus tokens through EOS or the length cap \citep{dflash}, $R$ is the total number of BF16 verification passes, and $S$ is the cumulative full-request wall time. Subtracting $N$ excludes the initial token emitted by prefill on each request. Consequently, PivotDraft improves post-prefill token throughput per second of total request time over a direct tree precisely when its acceptance gain outweighs its extra round overhead, i.e., $k_{\rm cascade}/k_{\rm direct}>m_{\rm cascade}/m_{\rm direct}$. Full-request throughput includes the $N/R$ term in Eq.~\eqref{eq:cost} \citep{leviathan,dflash}.

Table~\ref{tab:cells} breaks down the throughput in Table~\ref{tab:ablation-throughput} into post-prefill tokens and amortized request time per verification.

\begin{table}[H]
\centering\small
\caption{Post-prefill tokens emitted per BF16 verification $k$ and full-request milliseconds per verification $m$, aggregated over 480 requests (Eq.~\ref{eq:cost}).}
\label{tab:cells}
\begin{tabular}{lrrrrrrrr}
\toprule
& \multicolumn{2}{c}{4B greedy}&\multicolumn{2}{c}{4B sampled}&\multicolumn{2}{c}{8B greedy}&\multicolumn{2}{c}{8B sampled}\\
\cmidrule(lr){2-3}\cmidrule(lr){4-5}\cmidrule(lr){6-7}\cmidrule(lr){8-9}
Configuration & $k$ & $m$ & $k$ & $m$ & $k$ & $m$ & $k$ & $m$ \\
\midrule
\inputrows tables/factor_cells.tex
\bottomrule
\end{tabular}
\end{table}

\section{Runtime and additional checks}
\label{app:runtime}
The conditional drafter has a block length of 16. The greedy preview tracks eight recurrent-state paths per depth, and the sampled preview uses the conditional-mean approximation. The drafter screens 128 tokens per slot with a quantized base projection and retains 64 after rescoring with the original output weights. At $T=1$, both rankings include the position-indexed guide, and short tails can reuse saved edge scores. FP8 linear projections use E4M3 weights and activations with BF16 outputs. The 8B runtime records Python 3.12.3, PyTorch 2.8.0 with CUDA 12.8, Transformers 5.10.2, and Triton 3.4.0. Section~\ref{sec:experiments} describes the single-GPU hardware configuration.

The BF16 autoregressive reference in Section~\ref{sec:agreement} repeats the current token across 64 verifier rows and emits the first row's prediction at each step. For each target model, all 3,840 outputs across the four ablation configurations matched the 64-row BF16 serial reference token for token (480 prompts $\times$ two decoding modes $\times$ four configurations).

On Qwen3-8B, we also compared the 64-row verifier with Hugging Face's single-token BF16 SDPA implementation at identical prefixes. The two implementations selected the same next token at 6,784 of 6,816 positions (99.53\%) under greedy decoding and at 6,810 of 6,833 positions (99.66\%) under temperature-one sampling with shared randomness. The mean total variation distances between their next-token distributions were 0.00505 and 0.00486, respectively.
\begingroup
\postdisplaypenalty=10000
\section{Method details and equivalence proof}
\label{app:method-details}
\subsection{Conditional draft scores and tree construction}

At the start of a round, $\mathcal C_t$ is the BF16 KV cache for the confirmed prefix $x_{1:t}$. The last emitted token $h=x_{t+1}$ serves as the initial drafting anchor. Its KV entry has yet to be computed.

For anchor $a$ and context features $F$, the parallel Domino backbone maps $a$ and the mask embeddings to $M=16$ slot representations $z_1,\ldots,z_M$ \citep{domino}. We combine base logits with a recurrent path head \citep{dominotree} and, under sampling, a guide indexed by output position. The conditional token score is
\begin{equation}
\begin{aligned}
 b_j(w)&=W_w^\top z_j+\eta\,g_{J_j,w},\\
 c_j(w\mid u)&=b_j(w)+\delta_j(w\mid u),\\
 \delta_j(w\mid u)&=U_w^\top\operatorname{SiLU}(W_z z_j+W_r r_u+b)+b'_w,
\end{aligned}
\label{eq:draft-score}
\end{equation}
where $b_j(w)$ and $c_j(w\mid u)$ denote the base and path-conditioned scores of vocabulary token $w$ at slot $j\in\{1,\ldots,M\}$ following tree node $u$. The conditional residual $\delta_j(w\mid u)$ uses the third line for $j>1$, with $\delta_1(w\mid u)=0$ at the first slot. The recurrent state $r_u=\operatorname{GRU}(E_{\tau(u)},r_{\pi(u)})$ is updated from the embedding $E_{\tau(u)}$ of the node's token $\tau(u)$ and the state $r_{\pi(u)}$ of its parent $\pi(u)$, starting from $r_{\mathrm{root}}=\operatorname{GRU}(E_a,\mathbf 0)$. Vectors $W_w,U_w$ and scalar bias $b'_w$ are the readout parameters for token $w$, and $W_z,W_r,b$ are the shared projection parameters. At the one-based generated position $J_j=b_0+j-n_0$, $b_0$ is the block root position and $n_0$ is the prompt length. The position-aligned draws $g_{J_j,w}\stackrel{\mathrm{i.i.d.}}{\sim}\operatorname{Gumbel}(0,1)$ are scaled by $\eta=0.7$ under sampling ($T=1$) and $\eta=0$ under greedy decoding ($T=0$).

We screen a candidate shortlist for each slot and rank tree nodes by accumulated log-probability,
\begin{equation}
\begin{aligned}
 S(v)&=S(u)+\log q_j(\tau(v)\mid u),\\
 q_j(w\mid u)&=
 \frac{\exp\{\beta c_j(w\mid u)\}}
 {\sum_{w'\in\mathcal S_j}\exp\{\beta c_j(w'\mid u)\}},
\end{aligned}
\label{eq:draft-tree}
\end{equation}
where $S(v)$ denotes the accumulated path log-score of child $v$ of node $u$ in slot $j$, with $S(\mathrm{root})=0$, and $q_j(w\mid u)$ is the normalized transition score for token $w$. The token assigned to $v$ is $\tau(v)$, $\mathcal S_j$ is the rescored top-64 shortlist at slot $j$, and $\beta=0.8$ scales the conditional logits for tree search. Because $\log q_j(\tau(v)\mid u)\le0$, no child can outrank its parent. Each parent proposes up to eight children. Retaining the top-scoring nodes, with parents first on ties, thus yields an ancestor-closed draft tree.

During $T=1$ preview, a marginal-weighted state table approximates the predecessor histories at slots $j\ge2$. Endpoint redrafting uses exact path-wise states at both temperatures. The approximate state is
\begin{equation}
\begin{aligned}
 \omega_j(u\mid v)&=\frac{\mu_{j-1}(u)Q_j^0(v\mid u)}{\mu_j(v)},\\
 \widehat r_j(v)&=\operatorname{GRU}\!\left(E_v,\,
       \sum_{u\in\mathcal S_{j-1}}\omega_j(u\mid v)\,r_0(u)\right),
\end{aligned}
\label{eq:mean-state}
\end{equation}
where $\omega_j(u\mid v)$ is the posterior weight of predecessor token $u$ given token $v$ at slot $j$, and $\widehat r_j(v)$ is the aggregated recurrent state fed into slot $j+1$. The preliminary transition $Q_j^0(v\mid u)$ is the unscaled softmax transition probability computed from the single-token state $r_0(u)=\operatorname{GRU}(E_u,\mathbf 0)$. Starting from the first-slot distribution $\mu_1$, we propagate the slot marginal $\mu_j(v)=\sum_{u\in\mathcal S_{j-1}}\mu_{j-1}(u)Q_j^0(v\mid u)$ over the preceding shortlist $\mathcal S_{j-1}$. At $j=1$, the predecessor state is $r_0(a)$.

\subsection{Shared-cache attention and preview updates}

The FP8 proxy scores the root and 31 candidate rows using the BF16 target cache $\mathcal C_t$ for the confirmed prefix and provisional KV for the uncached rows. Each attention head computes
\begin{equation}
 o_u =
 \frac{\sum_{i\in\mathcal I_u}\exp(q_u^\top k_i/\sqrt{d_h})\,v_i}
      {\sum_{i\in\mathcal I_u}\exp(q_u^\top k_i/\sqrt{d_h})},
 \label{eq:shared-read}
\end{equation}
where $o_u$ is the attention head output at candidate node $u$, $q_u$ is the proxy query vector, $(k_i,v_i)$ is the key-value pair at index $i$ in the visible set $\mathcal I_u=\mathcal H_t\cup\mathcal P_s\cup\mathcal A(u)$, and $d_h$ is the attention head dimension. The set $\mathcal H_t$ indexes the confirmed prefix $x_{1:t}$ fetched directly from $\mathcal C_t$, $\mathcal P_s$ indexes the $s$ provisional trunk rows retained from an earlier preview pass in the same round, and $\mathcal A(u)$ denotes the ancestor chain of $u$ (including $u$) in the current tree. Rotary embeddings use logical position $t+s+1+d_u$ at tree depth $d_u$.

Starting at the root, the proxy follows its top prediction $\tilde y_1(u)$ while that prediction matches a child. For a matched path $(u_0,\ldots,u_d)$ of $d$ edges, the updated trunk and drafting anchor are
\begin{equation}
\begin{aligned}
 n&=\min\{d+1,M,S_{\max}-s\},\\
 P'&=P\,\Vert\,(u_0,\ldots,u_{n-1}),\\
 a'&=\tilde y_1(u_{n-1}),\qquad s'=s+n,
\end{aligned}
\label{eq:preview-step}
\end{equation}
where $n$ counts newly retained trunk rows, $P'$ is the updated trunk, $a'$ is the new endpoint token, and $s'$ is the updated trunk length. The operator $\Vert$ appends row records to the existing trunk $P$ of length $s$. Each record stores its token, provisional KV, tapped hidden features, runner-up $\tilde y_2$, and top-two score margin $\gamma$. The per-pass block length $M=16$ and total trunk capacity $S_{\max}=32$ bound the update over at most two preview passes. Even when $d=0$, the retained root supplies an off-tree endpoint.

Under greedy decoding, the preview rescores its two shortlisted choices with BF16 output weights on the proxy hidden state. At $T=1$, the proxy scores include the full position-indexed Gumbel draw. Near the output length cap, a tail-stopping rule skips preview when at most seven positions remain beyond the provisional trunk. If the retained trunk and one target successor can already fill the budget, the endpoint draft is omitted.

\subsection{Guard selection and endpoint budget}

Given the endpoint $a$ and features along the trunk $P=(p_0,\ldots,p_{s-1})$, the drafter constructs the endpoint subtree. We select runner-up guards at trunk positions with the smallest score margins, then allocate the remaining verifier rows to that subtree,
\begin{equation}
\begin{aligned}
 g&=\min(g_{\max},|I|),\\
 G&=\mathop{\arg\min}_{J\subseteq I,\ |J|=g}\sum_{i\in J}\gamma_i,\\
 B_{\rm tail}&=W-s-g,
\end{aligned}
\label{eq:row-allocation}
\end{equation}
where $g$ is the allocated guard count, $G$ selects the $g$ trunk positions with the smallest margins (breaking ties in trunk order), and $B_{\rm tail}$ is the number of rows available to the endpoint tree. The retained trunk has length $s$, and $I=\{i\in\{0,\ldots,s-1\}:\gamma_i<\tau_\gamma\}$ collects the positions whose top-two proxy score gap $\gamma_i$ falls below the margin threshold $\tau_\gamma=0.48$. Each selected position $i$ receives a runner-up leaf $\tilde y_2(p_i)$. We cap the guard count at $g_{\max}=4$ and use a total BF16 verification width of $W=64$. The endpoint rows are allocated in ancestor-closed order, including the root $a$, which attaches to $p_{s-1}$ if $s>0$. If the round skips preview, $s=g=0$ and $a=h$.

\subsection{Target decisions and cache commitment}

The verifier packs the trunk, guards and endpoint subtree into $W$ rows. For nodes $u$ and $v$ the tree mask is $M_{uv}$, and the target chooses token $y(u)$ at node $u$ according to
\refstepcounter{equation}\label{eq:ancestor-mask}%
\refstepcounter{equation}\label{eq:decision}%
\begin{equation*}
\begin{aligned}
 M_{uv}&=
 \begin{cases}
 0 & v\in\mathcal A(u),\\
 -\infty & \text{otherwise},
 \end{cases}\\
 y(u)&=\arg\max_w\!\left[\ell_u(w)+\mathbf 1_{\{T=1\}}g_{J(u),w}\right],
\end{aligned}
\tag{\ref*{eq:ancestor-mask}--\ref*{eq:decision}}
\end{equation*}
where $M_{uv}$ is the attention mask entry allowing candidate row $u$ to attend to $v$ only if $v$ lies in its packed-tree ancestor set $\mathcal A(u)$ (including $u$), in addition to the confirmed cache $\mathcal C_t$. The target-selected token $y(u)$ follows row $u$, $\ell_u(w)$ is the BF16 target logit for token $w$, and $\mathbf 1_{\{T=1\}}$ activates temperature-one sampling. The shared standard Gumbel draw $g_{J(u),w}$ uses the one-based output index $J(u)=\operatorname{pos}(u)+1-n_0$, where $\operatorname{pos}(u)$ is the row's logical position and $n_0$ is the prompt length.

To advance generation without redundant KV recomputation in the subsequent round, the verifier identifies the deepest target-consistent chain in parallel and commits its newly computed BF16 KV entries to the shared prefix cache. For a continuing round, path selection and commitment take the form
\begin{gather}
\begin{aligned}
 \chi(u)&=\prod_{v\in\mathcal A(u)\setminus\{\mathrm{root}\}}
       \mathbf 1\{\tau(v)=y(\pi(v))\},\\
 u^*&=\mathop{\arg\max}_{u:\,\chi(u)=1}d_u,
\end{aligned}\label{eq:match}\\
\begin{aligned}
 O&=(\tau(v_1),\ldots,\tau(v_d),y(v_d)),\\
 \mathcal C_{t'}&=\mathcal C_t\,\Vert\,
       \operatorname{KV}_{\mathrm{BF16}}(v_0,\ldots,v_d),\\
 t'&=t+d+1,\qquad h'=y(v_d),
\end{aligned}\label{eq:commit}
\end{gather}
where $\chi(u)\in\{0,1\}$ indicates whether every edge on the path to $u$ matches its parent's target decision, and $u^*$ is the accepted terminal node of maximum depth $d_u$. The newly emitted sequence $O$ includes the bonus token $y(v_d)$. The updated cache $\mathcal C_{t'}$ appends $\operatorname{KV}_{\mathrm{BF16}}(v_0,\ldots,v_d)$, the recomputed target states of the matched chain $(v_0,\ldots,v_d=u^*)$ rooted at $\tau(v_0)=h$. Thus $t'$ is the new confirmed cache boundary, and $h'$ is the emitted anchor whose KV will be materialized next round. If $d=0$, only the root's KV is committed and only its successor is emitted. At EOS or the length cap, output stops at the corresponding position in $O$.

\subsection{Equivalence with serial decoding}
Fix a prompt, a noise table and a tie-breaking rule. Suppose the tree and serial numerical backends choose the same target token on each shared prefix. For a prompt of length $n_0$, prefill establishes the common first output $x_{n_0+1}$. If the outputs agree through position $j-1$, Eq.~\eqref{eq:decision} selects the serial token at $j$. Equation~\eqref{eq:match} follows that token when a matching child exists. Otherwise Eq.~\eqref{eq:commit} emits it as the successor and starts a new round. By induction the emitted sequence agrees through stopping. In ideal arithmetic, Gumbel-max samples the target softmax at $T=1$. Conditioning proposals on the same noise changes which paths are covered. The target decision on each path still uses its original noise. Agreement of finite-precision decisions is an empirical premise checked in Section~\ref{sec:agreement}.

\endgroup
\end{document}